%% file: AAAI_Submission.tex
\documentclass[letterpaper]{article} 
\usepackage[preprint]{aaai2027} 
\usepackage[hyphens]{url} 
\usepackage{graphicx} 
\usepackage{natbib} 
\usepackage{caption} 
\usepackage{tabularx}
\usepackage{amsmath}
\usepackage{amssymb}
\usepackage{xspace} 
\usepackage{booktabs}
\usepackage{subcaption}

\def\sysname{BioAVNav\xspace}

\title{BioAVNav: Emulating Biological Multisensory Integration in a Hierarchical Framework for Audio-Visual Navigation}

\author{
    Hanyu Liu\equalcontrib,
    Guoxuan Chi\equalcontrib,
    Yuchong Gao,
    Danyang Li,
    Zheng Yang\corresponding
}
\affiliations{}

\begin{document}

\maketitle

\begin{abstract}
\input{content/1-abs}
\end{abstract}
\input{content/2-intro}
\input{content/3-Relatedwork}
\input{content/4-Methods}
\input{content/5-Experiment}

\input{content/6-Con}

\bibliography{reference}

\end{document}

%% file: content/1-abs.tex
Audio--visual navigation in multi-source environments requires an embodied agent to determine whether auditory and visual observations refer to the target, reject salient distractors, and retrieve useful history during long-horizon search. Existing methods often fuse modality-specific observations and memory features without explicitly modeling target-conditioned cross-modal congruency or selective information regulation, leading to false confirmation and redundant exploration. We propose BioAVNav, a bio-inspired hierarchical framework with two components. A congruency gate inspired by the superior temporal sulcus (STS) scores audio--visual event pairs using target identity, spatial agreement, and task-schema relevance, enhancing target-consistent evidence while suppressing incongruent pairs. A controller inspired by the prefrontal cortex (PFC) uses the task goal and inferred scene schema to filter current multi-sensory evidence and query multi-scale spatial memory for decision-relevant history. Experiments in multi-source environments show that BioAVNav improves navigation success, action efficiency, path efficiency, and target localization over representative baselines. Ablation studies confirm that both components contribute to these improvements, while further analyses show that the model forms scene-consistent task schemas and assigns higher readout weights to decision-relevant memories. Overall, BioAVNav provides a structured approach to target-conditioned multi-sensory regulation for embodied navigation under partial observability.

%% file: content/2-intro.tex
\section{Introduction}

Audio--visual navigation requires an embodied agent to locate a target by using visual observations and auditory cues. Audition provides non-line-of-sight information when the target is occluded, around a corner, or in another room, while vision supports semantic confirmation, spatial disambiguation, and obstacle-aware motion~\cite{chen2020learning, chen2021semantic, shi2025towards}. This complementarity makes audio--visual navigation a natural setting for studying multi-sensory decision-making under partial observability.

Recent studies have advanced visual navigation, audio--visual navigation, and memory-enhanced navigation by incorporating auditory semantics, directional cues, and scene memory into policy learning ~\cite{anderson2018evaluation, chaplot2020object, chen2020learning, chen2021semantic, fang2019scene, shi2025towards, pan2025planning}. However, many agents still encode visual, auditory, and historical observations separately and directly feed them into a policy module, where the policy network learns target confirmation, distractor suppression, information selection, and action prediction. This single-step decision paradigm, however, has limitations.

\begin{figure}[t]
\centering

\includegraphics[
    width=0.95\columnwidth
]{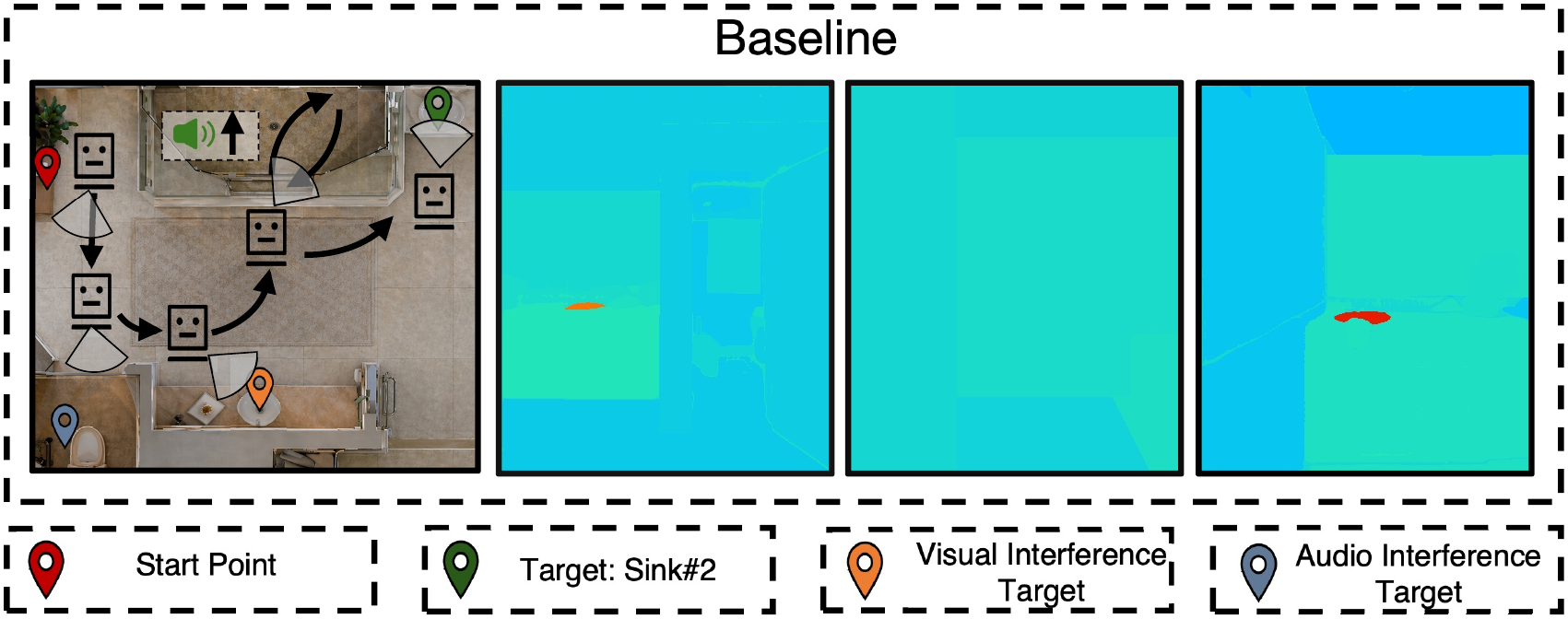}

\smallskip

\includegraphics[
    width=0.95\columnwidth
]{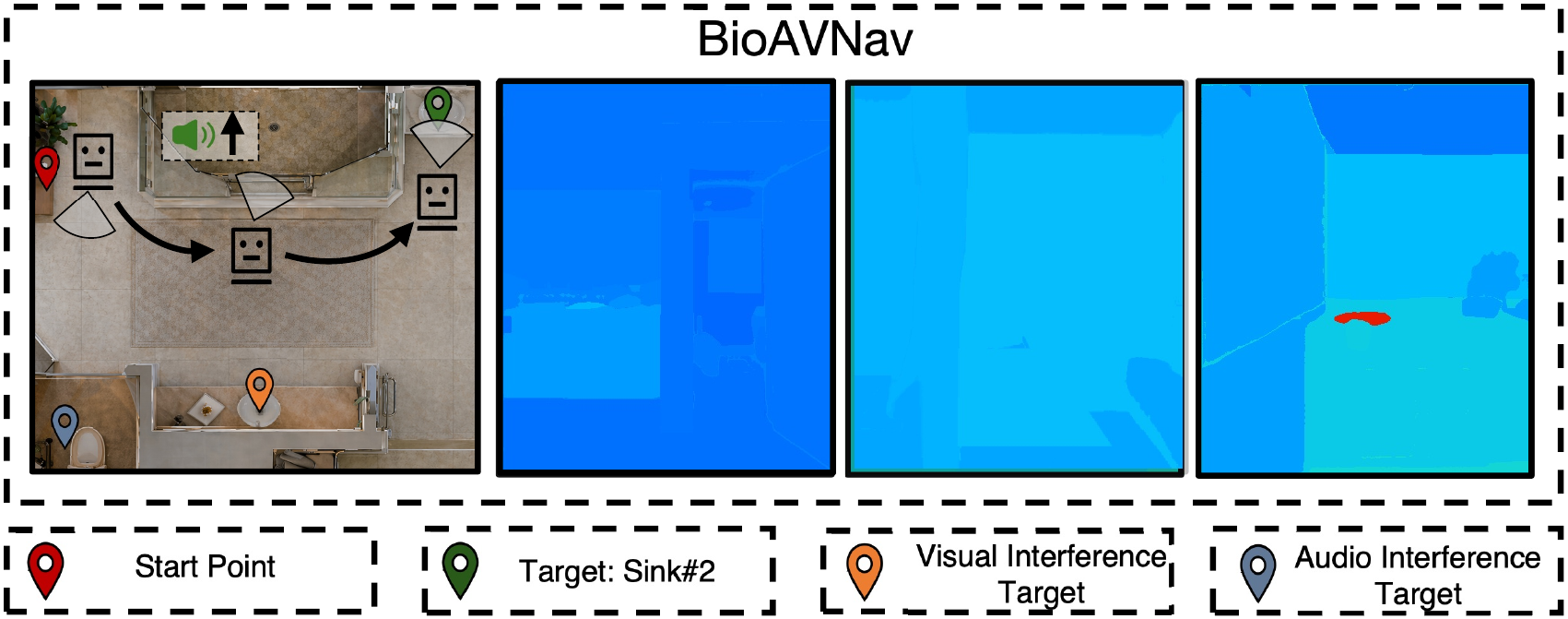}

\caption{Comparison of instance-level search tendencies in
multi-source audio--visual navigation. The baseline policy is more easily biased by salient but
task-irrelevant cues. BioAVNav produces a more target-related search pattern.}
\label{fig:intro}

\end{figure}

As shown in Fig.~\ref{fig:intro}, this limitation appears in two cases. \textbf{Competing Cue Bias.} When the target sound is distant or weak, an audio or visual distractor may become more salient and bias the agent toward task-irrelevant regions.
\textbf{Insufficient Target Evidence.} During cross-room search, the target is often invisible from the current viewpoint. Without reliable confirmation, the agent may repeatedly stop, turn, re-check, or follow misleading sound directions. These cases suggest that multi-source audio--visual navigation requires
explicit identification of target-supporting cross-modal evidence and structured regulation of perceptual and historical spatial information.

\begin{figure*}[t]
\centering

\begin{tabular}{
    @{}c
    @{\hspace{0.015\textwidth}}
    c
    @{\hspace{0.015\textwidth}}
    c@{}
}
    \raisebox{-0.5\height}{%
        \includegraphics[
            width=0.22\textwidth
        ]{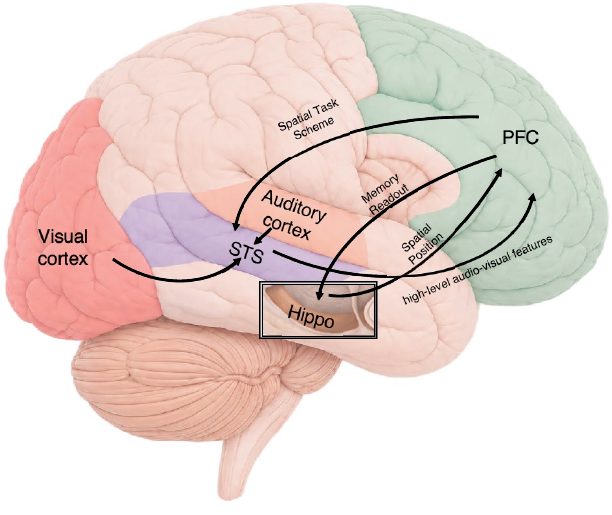}%
    }
    &
    \raisebox{-0.5\height}{%
        \includegraphics[
            width=0.31\textwidth
        ]{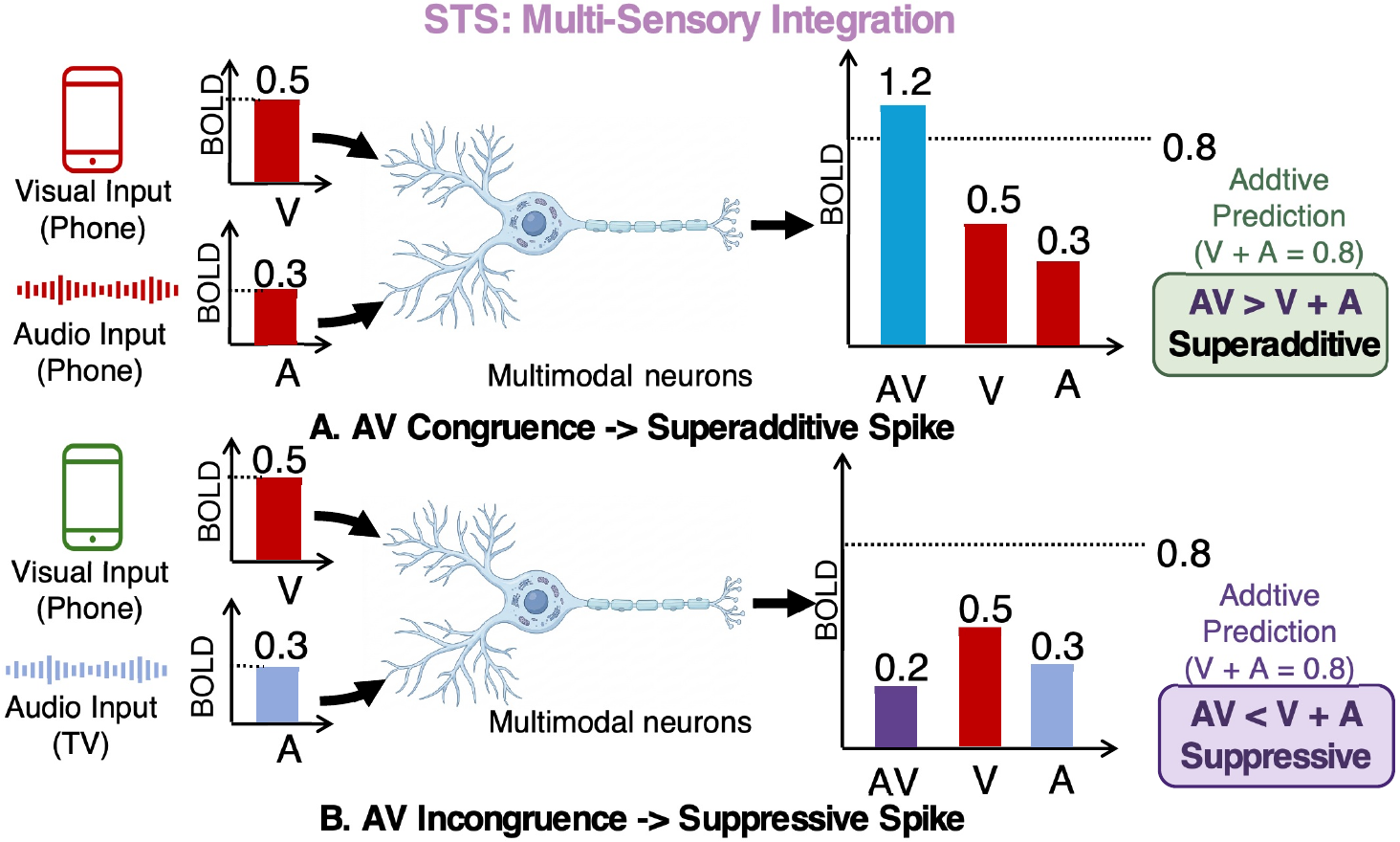}%
    }
    &
    \raisebox{-0.5\height}{%
        \includegraphics[
            width=0.31\textwidth
        ]{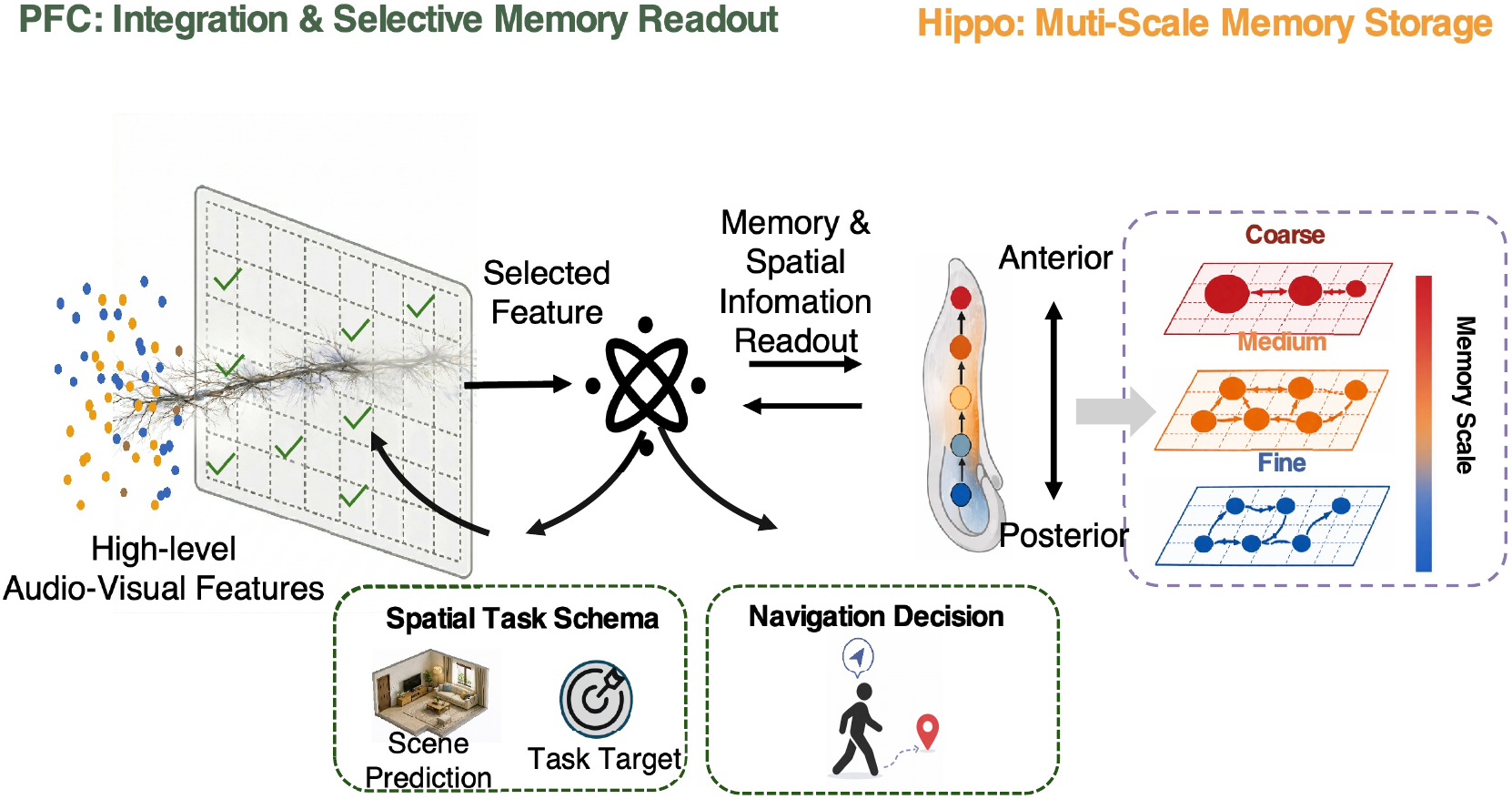}%
    }
\end{tabular}

\caption{Biological motivation of BioAVNav, illustrating the
biological organization of multisensory perception, spatial memory,
and navigation-related decision regulation.}
\label{fig:biological-motivation}
\end{figure*}

Human multi-sensory navigation provides a useful perspective on this problem as shown in Fig.\ref{fig:biological-motivation}. Biological agents are not thought to directly map raw sensory inputs to actions; perception and memory are regulated through hierarchical mechanisms before decisions are made ~\cite{xi2019cortical, chiou2016anterior, hockley2024auditory, preston2013interplay, shin2016multiple, van2024hierarchical, momennejad2025memory, cichy2016comparison, kell2018task}. Two mechanisms are particularly relevant. In the STS, auditory and visual evidence can be superadditively integrated when both modalities semantically match the task target and are mutually aligned in space, whereas incongruent inputs can be suppressed~\cite{xi2019cortical, plank2012neural}. In the PFC, current goals and scene context bias processing toward task-relevant perceptual and historical information while suppressing interference or redundancy ~\cite{chiou2016anterior, wu2026expectation, stawarczyk2021event, van2012schema, preston2013interplay, shin2016multiple, van2024hierarchical, mesgarani2012selective}. These mechanisms suggest that audio--visual navigation should include explicit congruency evaluation and goal-dependent information regulation before policy decisions.

Inspired by these biological mechanisms, we introduce \sysname, a bio-inspired hierarchical framework for audio--visual navigation. Rather than directly passing modality-specific observations and memory features to the policy network, \sysname organizes navigation into a structured process of cross-modal evidence evaluation, selective information regulation, and action prediction. It separates target-supporting evidence formation, distractor suppression, and decision-relevant memory retrieval into functionally explicit stages before policy learning. By regulating both current multi-sensory observation and historical spatial information, \sysname provides a more structured route from multi-sensory evidence evaluation to spatial decision-making in multi-distractor and cross-room navigation.

To summarize, our contributions are as follows.
\begin{itemize}
    \item We propose \sysname, a bio-inspired hierarchical framework that explicitly connects multi-sensory evidence evaluation, selective information regulation, and policy prediction for multi-source audio--visual navigation.

    \item Our proposed STS-Inspired Audio--Visual Congruency Gating module that constructs event-level auditory and visual descriptors and jointly evaluates target identity, spatial agreement, and task-schema relevance, enabling superadditive enhancement of target-congruent evidence and suppressive modulation of incongruent or distracting cues.

    \item We design a PFC-Inspired Selective Information Regulation module that filters current multi-sensory evidence and selectively retrieves decision-relevant information from multi-scale spatial memory according to the task goal and spatial task schema, producing a regulated decision state for long-horizon navigation.
\end{itemize}

%% file: content/3-Relatedwork.tex
\section{Related Work}

\subsection{Audio--Visual Navigation}

Embodied navigation includes PointGoal, ObjectGoal, vision-and-language, and memory-based settings, where agents act from egocentric observations and learned spatial representations~\cite{anderson2018evaluation, chaplot2020object, fang2019scene}. Audio--visual navigation further exploits sound to localize targets outside the visual field, with prior work studying end-to-end policies, semantic sound goals, waypoint prediction, omnidirectional perception, and memory-enhanced decision-making~\cite{chen2020learning, chen2021semantic, fang2019scene, shi2025towards}. ENMuS$^3$ extends this line to multi-source environments using sound-event descriptors and multi-scale scene memory~\cite{shi2025towards}. However, target confirmation, distractor suppression, and information selection are still largely left to the policy network; \sysname instead performs explicit target-conditioned audio--visual congruency evaluation before action prediction.

\subsection{Biological Mechanisms for Multisensory and Decision Regulation}

Biological evidence suggests a functional separation between multisensory evidence formation and goal-directed control. STS-related studies show that semantically and spatially congruent auditory and visual inputs can be enhanced, whereas incongruent inputs are suppressed; psychophysical findings further characterize the spatial tolerance of cross-modal integration~\cite{xi2019cortical, plank2012neural, lewald2003cross, stenzel2018perceptual, berghi2020audio}. Top-down goals and scene schemas bias perceptual processing, while PFC--hippocampal interactions support selective retrieval of task-relevant memories during navigation and memory-guided behavior~\cite{chiou2016anterior, wu2026expectation, stawarczyk2021event, van2012schema, hockley2024auditory, preston2013interplay, jadhav2012awake, shin2016multiple, van2024hierarchical}. Motivated by these findings, \sysname combines STS-inspired congruency gating with PFC-inspired selective regulation in a hierarchical framework for multi-source audio--visual navigation.

%% file: content/4-Methods.tex
\section{Methods}
\label{sec:method}

\subsection{Problem Formulation and Framework Overview}
\label{sec:method-overview}

We consider multi-source audio--visual navigation in indoor
environments. At each time step $t$, the agent receives an RGB-D
observation $I_t^V$, a binaural audio observation $I_t^A$, its current
pose $p_t$, and the previous action $a_{t-1}$. Given a target sound
category $L^\ast$, the agent selects an action $a_t$ from a discrete
action space consisting of moving forward, turning left, turning
right, and stopping. The objective is to efficiently reach the target
sound source under partial observability and competing sensory cues.

\begin{figure*}[t]
    \centering
    \includegraphics[
        width=0.78\textwidth
    ]{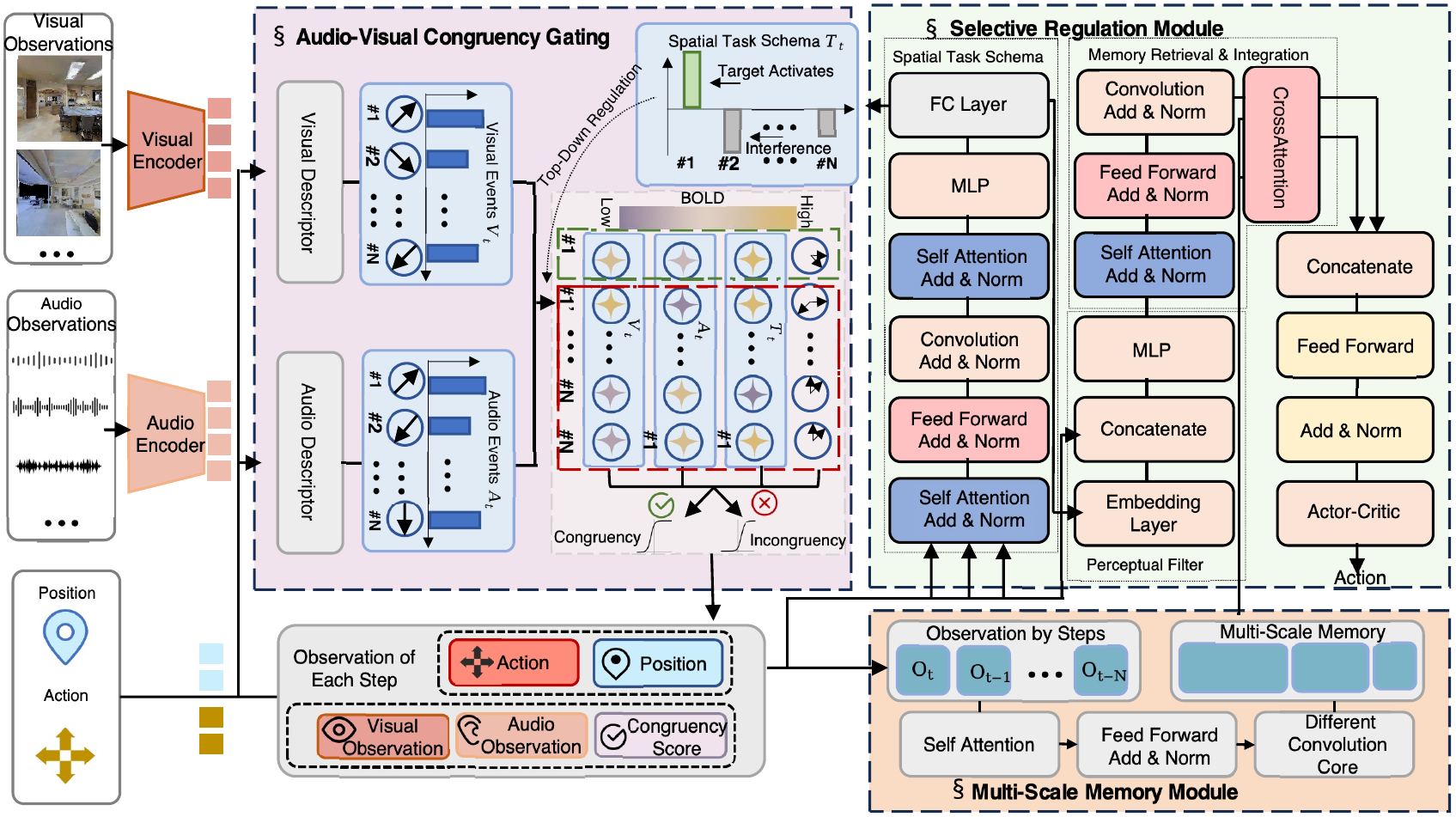}
    \caption{Overview of the proposed BioAVNav framework.}
    \label{fig:bioavnav-overview}
\end{figure*}

As shown in Fig.~\ref{fig:bioavnav-overview}, \sysname organizes
perception, memory, and policy prediction into a hierarchical process.
A schema branch in the PFC-Inspired Selective Information Regulation
module infers the spatial task schema $\mathbf T_t$ from observation
history and provides top-down context for audio--visual integration.
The STS-Inspired Audio--Visual Congruency Gating module constructs
visual and auditory event descriptors and evaluates their target
identity, spatial agreement, and task-schema relevance. The resulting
congruency scores are combined with current sensory and agent-state
features to form the current observation. The PFC-inspired module then
filters current evidence and retrieves decision-relevant history from
multi-scale spatial memory before final action prediction. The forward
process is summarized as
\begin{equation}
\begin{aligned}
\{I_t^V,I_t^A,p_t,a_{t-1},L^\ast\}
&\rightarrow
\{\mathbf V_t,\mathbf A_t,\mathbf T_t\}
\rightarrow \mathbf g_t^{\mathrm{cons}} \\
&\rightarrow
\{\mathbf o_t,\mathbf M_t\}
\rightarrow \mathbf d_t
\rightarrow a_t,
\end{aligned}
\label{eq:forward-process}
\end{equation}
where $\mathbf V_t$ and $\mathbf A_t$ are the visual and auditory
event descriptors, $\mathbf T_t$ is the spatial task schema,
$\mathbf g_t^{\mathrm{cons}}$ is the congruency score vector,
$\mathbf o_t$ is the current observation,
$\mathbf M_t$ is the multi-scale spatial memory, and $\mathbf d_t$ is
the final decision state.

\subsection{STS-Inspired Audio--Visual Congruency Gating}
\label{sec:congruency-gating}

Biological audio--visual integration does not simply combine auditory
and visual inputs using fixed weights. Goal and contextual signals
first modulate the effective strength of sensory evidence. The STS
subsequently integrates the modulated inputs according to semantic and
spatial congruency: mutually congruent evidence elicits enhanced
multisensory responses, whereas incongruent evidence is suppressed~\cite{xi2019cortical,plank2012neural}. Inspired by this process, our
STS-inspired module constructs event-level descriptors, uses the
spatial task schema provided by the PFC-inspired module for top-down
modulation, and computes congruency scores through superadditive
enhancement and suppressive modulation.

\paragraph{Event-Level Audio--Visual Descriptors.}
Candidate visual regions and sound categories are represented as events
characterized by perceptual strength, spatial direction, and semantic
category. A visual encoder extracts the feature $\mathbf z_t^V$ from
the RGB-D observation, and OWLv2 detects candidate regions in a shared
vision--language semantic space~\cite{minderer2023scaling}. For the
$j$-th region, the detector provides its activation strength $v_j$,
semantic category $L_j^V$, and bounding-box location, from which its
egocentric azimuth $\theta_j^V$ is derived. The visual event is
\begin{equation}
V_j=(v_j,\theta_j^V,L_j^V),
\label{eq:visual-event}
\end{equation}
and $n_V$ retained events are organized as
\begin{equation}
\mathbf V_t=
\begin{bmatrix}
v_1 & \cdots & v_{n_V}\\
\theta_1^V & \cdots & \theta_{n_V}^V\\
L_1^V & \cdots & L_{n_V}^V
\end{bmatrix}
\in\mathbb R^{3\times n_V}.
\label{eq:visual-event-matrix}
\end{equation}
Here, semantic labels are represented by category indices and each
column corresponds to one visual event.

The audio encoder extracts $\mathbf z_t^A$ from the binaural
observation. An auditory localization--semantic mapping network,
consisting of convolutional layers, a bidirectional long short-term
memory network, and an attention layer, jointly estimates category
activation and sound direction. The convolutional layers capture local
time--frequency patterns, the recurrent layers model temporal
dependencies, and attention aggregates segments relevant to semantic
recognition and spatial localization. For each category $c$, the network
produces three directional responses $q_t^x(c)$, $q_t^y(c)$, and
$q_t^z(c)$. Its continuous activation and azimuth in the navigation
reference frame are
\begin{equation}
\begin{aligned}
a_t(c)
&=\operatorname{norm}\!\left(
\sqrt{[q_t^x(c)]^2+[q_t^y(c)]^2+[q_t^z(c)]^2}
\right),\\
\theta_t^A(c)
&=\operatorname{wrap}\!\left(
\operatorname{atan2}(q_t^y(c),q_t^x(c))+\psi_t
\right),
\end{aligned}
\label{eq:auditory-activation-direction}
\end{equation}
where $\psi_t$ is the current heading and
$\operatorname{norm}(\cdot)$ maps activation to $[0,1]$. The $i$-th
auditory event is
\begin{equation}
A_i=(a_i,\theta_i^A,L_i^A),
\label{eq:auditory-event}
\end{equation}
where $a_i=a_t(c_i)$, $\theta_i^A=\theta_t^A(c_i)$, and $L_i^A=c_i$.
For $n_A$ categories, the auditory event descriptors are
\begin{equation}
\mathbf A_t=
\begin{bmatrix}
a_1 & \cdots & a_{n_A}\\
\theta_1^A & \cdots & \theta_{n_A}^A\\
L_1^A & \cdots & L_{n_A}^A
\end{bmatrix}
\in\mathbb R^{3\times n_A}.
\label{eq:auditory-event-matrix}
\end{equation}
Unlike binary sound-presence indicators, $a_i$ preserves continuous
category evidence for subsequent task modulation and cross-modal
congruency evaluation.

\paragraph{Schema-Conditioned Top-Down Modulation.}
The signed spatial task schema $\mathbf T_t$, inferred by the
PFC-inspired schema branch described in
following subsection, modulates auditory and visual
event strengths. For an auditory event $A_i$ and a visual event $V_j$,
their sensory input and top-down modulation weights are
\begin{equation}
\mathbf x_{ji}
=
\begin{bmatrix}
a_i\\
v_j
\end{bmatrix},
\qquad
\mathbf w_{ji}
=
\begin{bmatrix}
1+T_t(L_i^A)\\
1+T_t(L_j^V)
\end{bmatrix}
\in[0,2]^2.
\label{eq:top-down-modulation}
\end{equation}
The schema therefore enhances contextually supported target events
while attenuating likely non-target events before cross-modal
congruency evaluation.

\paragraph{Target-Semantic and Spatial Congruency.}
The target-semantic congruency of the auditory event $A_i$ and the
visual event $V_j$ is defined by whether both event labels match the
task target $L^\ast$:
\begin{equation}
m_{ji} =
\begin{cases}
1, & L_i^A = L_j^V = L^\ast,\\
-1, & \text{otherwise},
\end{cases}
\label{eq:target-semantic-congruency}
\end{equation}
so a positive response is generated only when both the auditory and
visual events semantically match the navigation target; otherwise, the
event pair is treated as semantically incongruent.

Their angular difference is
\begin{equation}
\Delta\theta_{ji}
=
\operatorname{wrap}(\theta_j^V-\theta_i^A),
\label{eq:angular-difference}
\end{equation}
and the corresponding spatial congruency term is
\begin{equation}
q_{ji}
=
-\left|\frac{\Delta\theta_{ji}}{\theta_0}\right|
\exp\!\left(
\left|\frac{\Delta\theta_{ji}}{\theta_0}\right|-1
\right),
\label{eq:spatial-congruency}
\end{equation}
where $\theta_0$ is an empirically established angular scale for
audio--visual spatial congruency and is set to $15^\circ$, following
human psychophysical findings~\cite{berghi2020audio,lewald2003cross,stenzel2018perceptual}.
Spatially aligned events receive little inhibition, whereas larger
angular disparities are progressively suppressed. The semantic and
spatial terms form the event-pair bias
\begin{equation}
\mathbf b_{ji}
=
\begin{bmatrix}
m_{ji}\\
q_{ji}
\end{bmatrix}
\in\mathbb R^2.
\label{eq:event-pair-bias}
\end{equation}

\paragraph{Superadditive Enhancement and Suppressive Gating.}
The response of each audio--visual event pair is
\begin{equation}
r_{ji}
=
f\!\left(
\mathbf w_{ji}^{\top}\mathbf x_{ji}
+\mathbf 1_2^{\top}\mathbf b_{ji}
\right),
\
f(u)=\frac{2}{1+\exp[-2(u-1)]},
\label{eq:event-pair-response}
\end{equation}
where $\mathbf 1_2=[1,1]^\top$. Positive task modulation, target
identity, and spatial alignment jointly move the input toward the
high-response region of $f(\cdot)$, producing superadditive enhancement
of target-congruent evidence. Negative schema modulation or cross-modal
incongruency decreases the response and yields suppressive modulation.

At time step $t$, $n_V$ visual events and $n_A$ auditory events form
$N=n_Vn_A$ pairs. Their inputs, modulation weights, and congruency
biases are organized as
\begin{equation}
\begin{aligned}
\mathbf X_t
&=
[\mathbf x_{11}^{\top},\ldots,
\mathbf x_{n_Vn_A}^{\top}]^{\top}
\in\mathbb R^{N\times2},\\
\mathbf W_t
&=
[\mathbf w_{11}^{\top},\ldots,
\mathbf w_{n_Vn_A}^{\top}]^{\top}
\in\mathbb R^{N\times2},\\
\mathbf B_t
&=
[\mathbf b_{11}^{\top},\ldots,
\mathbf b_{n_Vn_A}^{\top}]^{\top}
\in\mathbb R^{N\times2}.
\end{aligned}
\label{eq:event-pair-matrices}
\end{equation}
All responses are computed simultaneously as
\begin{equation}
\mathbf r_t
=
f\!\left(
(\mathbf W_t\odot\mathbf X_t)\mathbf 1_2
+\mathbf B_t\mathbf 1_2
\right)
\in\mathbb R^N,
\label{eq:matrix-integration}
\end{equation}
where $\odot$ denotes element-wise multiplication and $f(\cdot)$ is
applied element-wise. The response vector is reshaped into
\begin{equation}
\mathbf R_t=
\begin{bmatrix}
r_{11} & \cdots & r_{1n_A}\\
\vdots & \ddots & \vdots\\
r_{n_V1} & \cdots & r_{n_Vn_A}
\end{bmatrix}
\in\mathbb R^{n_V\times n_A}.
\label{eq:congruency-matrix}
\end{equation}
Let $i^\ast$ denote the auditory-event index satisfying
$L_{i^\ast}^A=L^\ast$. The congruency score vector is
\begin{equation}
\mathbf g_t^{\mathrm{cons}}
=
\mathbf R_t[:,i^\ast]
\in\mathbb R^{n_V}.
\label{eq:congruency-score-vector}
\end{equation}
Each element indicates how strongly a visual candidate is supported by
auditory evidence from the specified target category.

\subsection{PFC-Inspired Selective Information Regulation}
\label{sec:selective-regulation}

During biological navigation, the PFC regulates which perceptual
signals and stored experiences participate in the current decision.
Task goals and scene context bias processing toward relevant evidence
while suppressing interference, and PFC--hippocampal interactions
support selective retrieval of behaviorally relevant spatial memories~\cite{chiou2016anterior,wu2026expectation,stawarczyk2021event,
van2012schema,jadhav2012awake,preston2013interplay,
shin2016multiple,van2024hierarchical}. Following this mechanism, the
PFC-inspired module first infers a spatial task schema for top-down
regulation and then selectively regulates current multisensory and historical spatial information before the actor--critic policy.

\paragraph{Spatial Task Schema and Top-Down Modulation.}
The spatial task schema predicts scene, object, and furnishing
categories likely to appear in the current or nearby environment.
Historical visual, auditory, pose, and action features are processed by
self-attention and temporal pooling and mapped into a unified category
space. The prediction branch is separately pre-trained using the
dataset-provided multi-hot scene labels and multi-label binary
cross-entropy, and is then frozen during navigation-policy optimization.
At test time, it infers the schema solely from observation history.
The predicted category probabilities are converted into a signed
task-conditioned schema by assigning a positive sign to the target
category and negative signs to all non-target categories:
\begin{equation}
\mathbf T_t
=
[T_t(1),\ldots,T_t(C)]^\top
\in[-1,1]^C.
\label{eq:spatial-task-schema}
\end{equation}
Here, $T_t(c)>0$ represents the predicted contextual likelihood of the
target category, whereas $T_t(c)<0$ represents a likely non-target
category that may act as a distractor. The resulting schema provides
top-down modulation for STS-inspired congruency gating and conditions
the subsequent regulation of current perception and spatial memory.

\paragraph{Perceptual Filtering.}
The current visual feature $\mathbf z_t^V$, auditory feature
$\mathbf z_t^A$, congruency scores $\mathbf g_t^{\mathrm{cons}}$, pose
embedding $\phi_p(p_t)$, and previous action embedding
$\phi_a(a_{t-1})$ are concatenated as
\begin{equation}
\mathbf o_t
=
[\mathbf z_t^V;
 \mathbf z_t^A;
 \mathbf g_t^{\mathrm{cons}};
 \phi_p(p_t);
 \phi_a(a_{t-1})].
\label{eq:observation-encoding}
\end{equation}
An embedding layer first projects $\mathbf o_t$. The projected
observation is concatenated with the spatial task schema $\mathbf T_t$
and target-category embedding $\phi_L(L^\ast)$, and then passed through
an MLP to produce $\widetilde{\mathbf o}_t$. This perceptual filter
retains target- and scene-consistent evidence while attenuating
distracting or redundant content before selective memory retrieval and
decision-making.

\paragraph{Memory Retrieval and Integration.}
Previous observations
$\{\mathbf o_{t-1},\ldots,\mathbf o_{t-N}\}$ are encoded as the
multi-scale spatial memory $\mathbf M_t$. Multiple convolutional
kernels with different temporal receptive fields capture short-term
local transitions and longer-term spatial dependencies, while
self-attention and a feed-forward layer further organize the historical
representations~\cite{norman2022multiscale,hindy2016linking,momennejad2025memory}.
The task-regulated current representation $\widetilde{\mathbf o}_t$
then serves as the query in cross-attention, with $\mathbf M_t$
providing the keys and values. This retrieval process selectively
emphasizes historical states consistent with the target, spatial task
schema, and current navigation status, while reducing the influence of
redundant or weakly informative history. The retrieved memory
$\mathbf h_t^{M}$ is concatenated with $\widetilde{\mathbf o}_t$ and
mapped to the decision state
\begin{equation}
\mathbf d_t
=
\operatorname{FFN}\!\left(
[\widetilde{\mathbf o}_t;\mathbf h_t^{M}]
\right).
\label{eq:decision-state}
\end{equation}

\paragraph{Policy Learning.}
The actor predicts $\pi_\theta(a_t\mid\mathbf d_t)$, whereas the critic
estimates $V_\omega(\mathbf d_t)$. With the separately pre-trained
spatial task schema predictor frozen, we train the actor--critic policy
using decentralized distributed proximal policy optimization. The
navigation objective is
\begin{equation}
\begin{aligned}
\mathcal L
={}&
-\mathbb E_t\Big[
\min\Big(
\rho_t(\theta)\widehat A_t,
\operatorname{clip}\big(
\rho_t(\theta),1-\epsilon,1+\epsilon
\big)\widehat A_t
\Big)
\Big]\\
&+
c_V\mathbb E_t\Big[
\big(
V_\omega(\mathbf d_t)-\widehat R_t
\big)^2
\Big]
-
c_H\mathbb E_t\Big[
\mathcal H\big(
\pi_\theta(\cdot\mid\mathbf d_t)
\big)
\Big],
\end{aligned}
\label{eq:overall-training-objective}
\end{equation}
where
$\rho_t(\theta)=
\pi_\theta(a_t\mid\mathbf d_t)/
\pi_{\theta_{\mathrm{old}}}(a_t\mid\mathbf d_t)$
is the policy probability ratio, $\widehat A_t$ is the advantage
estimate, $\widehat R_t$ is the target return, and $\epsilon$ is the
clipping threshold. The coefficients $c_V$ and $c_H$ balance the value
loss and policy entropy, respectively.

%% file: content/5-Experiment.tex
\section{Experiments}
\label{sec:experiments}

\subsection{Experimental Setup}
\label{sec:experimental-setup}

\paragraph{Environments and Simulator.}
We conduct all experiments in the Matterport3D indoor
environments~\cite{Matterport3D} using the Habitat
simulation platform. RGB-D observations and binaural acoustic
signals are rendered with SoundSpaces~\cite{chen2020learning}.
Audio clips from BeDAViN~\cite{shi2025towards} are used to
instantiate target and interfering sound sources in multi-source
navigation episodes.

\paragraph{Scenario Configurations.}
We evaluate all methods in multi-source scenarios. In each episode, multiple sound events are simultaneously active, with one sound category specified as the navigation target and the remaining sound sources serving as task-irrelevant distractors. Visual same-class distractors refer to non-target objects sharing the target category. The test set contains approximately 5.8 same-class visual distractors and 2.9 audio distractors per episode on average. The evaluation episodes cover diverse indoor layouts, target categories, source locations, and distractor configurations. All methods are tested on 10 Matterport3D scenes and each containing 100 navigation episodes.

\paragraph{Evaluation Metrics.}
Following standard audio-visual navigation protocols~\cite{anderson2018evaluation,chen2020learning,
chen2021semantic,shi2025towards}, we report success rate (SR),
success weighted by inverse path length (SPL), success weighted by
inverse number of actions (SNA), and distance to goal (DTG).

\paragraph{Baseline Methods.}
We compare \sysname with seven representative baselines:
\textbf{Random}, which samples navigation actions randomly;
\textbf{Goal Follower}, which follows the estimated target-sound
direction; \textbf{ObjectGoal}~\cite{chaplot2020object}, a visual
object-navigation policy; \textbf{AV-Nav}~\cite{chen2020learning},
an end-to-end audio-visual reinforcement learning policy;
\textbf{SAVi}~\cite{chen2021semantic}, which combines target-sound
localization with Transformer-based decision-making;
\textbf{SMT + Audio}, which extends the Scene Memory Transformer
\cite{fang2019scene} with auditory observations; and
\textbf{ENMuS$^3$}~\cite{shi2025towards}, which integrates a sound
event descriptor with a multi-scale scene memory transformer. All methods are evaluated using the same multi-source episodes, reward function, and action space. Where applicable, they receive the same RGB-D, binaural audio, pose, previous-action, and
target-category inputs.

\subsection{Comparison with State-of-the-Art}
\label{sec:sota-comparison}

\begin{table*}[!t]
\centering
\small

\begin{tabular}{@{}lcccccccccccc@{}}
\toprule
& \multicolumn{4}{c}{%
    \shortstack{\textbf{Overall Performance}}}
& \multicolumn{4}{c}{%
    \textbf{One-room Traversal}}
& \multicolumn{4}{c}{%
    \textbf{Two-room Traversal}} \\
\cmidrule(lr){2-5}
\cmidrule(lr){6-9}
\cmidrule(lr){10-13}

\textbf{Method}
& \textbf{SR$\uparrow$}
& \textbf{SPL$\uparrow$}
& \textbf{SNA$\uparrow$}
& \textbf{DTG$\downarrow$}
& \textbf{SR$\uparrow$}
& \textbf{SPL$\uparrow$}
& \textbf{SNA$\uparrow$}
& \textbf{DTG$\downarrow$}
& \textbf{SR$\uparrow$}
& \textbf{SPL$\uparrow$}
& \textbf{SNA$\uparrow$}
& \textbf{DTG$\downarrow$} \\
\midrule

Random
& 1.0\% & 0.5\% & 0.8\% & 12.5
& 1.4\% & 0.7\% & 1.0\% & 11.0
& 1.5\% & 0.8\% & 1.1\% & 10.7 \\

Goal Follower
& 1.0\% & 0.6\% & 0.9\% & 12.3
& 1.4\% & 0.8\% & 1.2\% & 10.8
& 1.5\% & 0.9\% & 1.3\% & 10.5 \\

ObjectGoal
& 3.1\% & 1.1\% & 1.6\% & 11.3
& 4.2\% & 1.6\% & 2.3\% & 9.8
& 4.4\% & 1.7\% & 2.4\% & 9.5 \\

SAVi
& 18.9\% & 8.0\% & 8.9\% & 9.2
& 24.5\% & 10.7\% & 12.2\% & 7.4
& 25.1\% & 11.1\% & 13.0\% & 7.0 \\

AV-Nav
& 26.1\% & 11.8\% & 17.2\% & 9.0
& 33.4\% & 15.7\% & 22.8\% & 7.2
& 34.1\% & 16.3\% & 23.6\% & 6.8 \\

SMT + Audio
& 36.2\% & 16.9\% & 23.4\% & 7.1
& 44.8\% & 21.5\% & 30.1\% & 5.4
& 45.6\% & 22.4\% & 31.0\% & 4.9 \\

ENMuS$^{3}$
& 43.2\% & 24.3\% & 35.5\% & 6.1
& 56.7\% & 26.0\% & 43.9\% & 4.4
& 58.8\% & 30.8\% & 45.2\% & 3.6 \\

\midrule

\textbf{BioAVNav}
& \textbf{50.4\%} & \textbf{29.2\%}
& \textbf{40.0\%} & \textbf{5.4}
& \textbf{63.5\%} & \textbf{29.8\%}
& \textbf{51.9\%} & \textbf{4.1}
& \textbf{64.4\%} & \textbf{38.0\%}
& \textbf{52.7\%} & \textbf{3.3} \\

\bottomrule
\end{tabular}

\medskip

\begin{tabular}{@{}lcccccccccccc@{}}
\toprule
& \multicolumn{4}{c}{%
    \textbf{Three-room Traversal}}
& \multicolumn{4}{c}{%
    \textbf{Four-room Traversal}}
& \multicolumn{4}{c}{%
    \textbf{Five-room Traversal}} \\
\cmidrule(lr){2-5}
\cmidrule(lr){6-9}
\cmidrule(lr){10-13}

\textbf{Method}
& \textbf{SR$\uparrow$}
& \textbf{SPL$\uparrow$}
& \textbf{SNA$\uparrow$}
& \textbf{DTG$\downarrow$}
& \textbf{SR$\uparrow$}
& \textbf{SPL$\uparrow$}
& \textbf{SNA$\uparrow$}
& \textbf{DTG$\downarrow$}
& \textbf{SR$\uparrow$}
& \textbf{SPL$\uparrow$}
& \textbf{SNA$\uparrow$}
& \textbf{DTG$\downarrow$} \\
\midrule

Random
& 1.0\% & 0.5\% & 0.8\% & 12.3
& 0.7\% & 0.3\% & 0.6\% & 13.5
& 0.4\% & 0.2\% & 0.3\% & 15.0 \\

Goal Follower
& 1.0\% & 0.6\% & 0.9\% & 12.1
& 0.7\% & 0.4\% & 0.6\% & 13.4
& 0.4\% & 0.2\% & 0.3\% & 14.7 \\

ObjectGoal
& 3.1\% & 1.1\% & 1.6\% & 11.0
& 2.1\% & 0.7\% & 1.0\% & 12.2
& 1.5\% & 0.5\% & 0.7\% & 14.0 \\

SAVi
& 18.5\% & 7.7\% & 8.6\% & 8.8
& 14.7\% & 6.0\% & 6.5\% & 10.0
& 10.8\% & 4.3\% & 4.9\% & 12.4 \\

AV-Nav
& 25.8\% & 11.4\% & 16.9\% & 8.6
& 19.7\% & 8.4\% & 12.3\% & 10.1
& 14.9\% & 6.2\% & 9.1\% & 12.2 \\

SMT + Audio
& 36.0\% & 16.6\% & 23.0\% & 6.5
& 29.7\% & 13.0\% & 18.1\% & 8.3
& 24.0\% & 10.3\% & 14.4\% & 11.8 \\

ENMuS$^{3}$
& 41.3\% & 22.9\% & 32.6\% & 5.8
& 31.6\% & 18.3\% & 23.9\% & 8.0
& 25.0\% & 15.1\% & 19.4\% & 11.3 \\

\midrule

\textbf{BioAVNav}
& \textbf{49.4\%} & \textbf{30.5\%}
& \textbf{37.5\%} & \textbf{4.4}
& \textbf{41.5\%} & \textbf{27.1\%}
& \textbf{30.7\%} & \textbf{6.1}
& \textbf{31.3\%} & \textbf{19.4\%}
& \textbf{21.9\%} & \textbf{9.5} \\

\bottomrule
\end{tabular}

\caption{Performance comparison between BioAVNav and representative
navigation methods on the complete multi-source test set and on subsets
with different cross-room traversal lengths.}
\label{tab:main_results}
\end{table*}
Table~\ref{tab:main_results} compares \sysname with representative baselines on the complete multi-source test set and on subsets with different traversal lengths. All methods are trained and evaluated under identical multi-source settings. \sysname achieves the best performance across all four metrics on the complete test set and every
traversal subset. Compared with ENMuS$^3$, the strongest baseline, \sysname improves SR, SPL, and SNA by $7.2$, $4.9$, and $4.5$ percentage points, respectively, while reducing DTG by $0.7$\,m on the complete test set.

Each traversal subset contains, on average, more than three same-class distractors. Although the overall performance of all methods generally decreases as the search route spans more rooms, \sysname consistently
maintains a clear advantage. In particular, on the four-room subset with an average of $7.6$ same-class distractors, \sysname outperforms ENMuS$^3$ by $9.9$ and $8.8$ percentage points in SR and SPL, respectively, while reducing DTG by $1.9$\,m. The joint improvements in SR and DTG indicate fewer searches toward target-irrelevant regions, whereas the gains in SPL and SNA show that the higher success rate is not achieved through longer trajectories or additional confirmation actions. These results demonstrate the effectiveness of audio--visual
congruency evaluation and selective regulation of  perceptual and historical information for multi-distractor, cross-room navigation.

\subsection{Ablation and Mechanism Analysis}
\label{sec:ablation-analysis}

We construct seven variants to evaluate the core components:
w/o AV Congruency Gating, and
w/o Selective Regulation, which removes
regulation of current perception and historical spatial
information.

\begin{table}[!t]
    \centering
    \small
    \setlength{\tabcolsep}{2.2pt}
    \renewcommand{\arraystretch}{1.05}
    \begin{tabular}{@{}lcccc@{}}
        \toprule
        Variant
        & SR
        & SPL
        & SNA
        & DTG \\
        \midrule
        w/o AV Congruency Gating
        & 40.5\% & 22.5\% & 33.5\% & 7.1 \\
        w/o Target-Semantic Congruency
        & 41.2\% & 23.0\% & 34.9\% & 6.8 \\
        w/o Spatial Congruency
        & 43.1\% & 23.9\% & 33.7\% & 6.3 \\
        w/o Selective Regulation
        & 41.7\% & 23.3\% & 34.0\% & 6.4 \\
        w/o Spatial Task Schema
        & 46.2\% & 28.7\% & 39.4\% & 5.5 \\
        w/o Perceptual Filter
        & 44.6\% & 25.7\% & 34.1\% & 6.0 \\
        w/o Memory Retrieval \& Integration
        & 42.8\% & 23.4\% & 34.7\% & 6.4 \\
        \bottomrule
    \end{tabular}
    \caption{Ablation of the two core modules and their internal
    components.}
    \label{tab:core-ablation}
\end{table}

As shown in Table~\ref{tab:core-ablation}, removing either module degrades navigation success and efficiency. Without congruency gating, the policy cannot explicitly determine whether current auditory and visual events jointly support the target, making it more susceptible to salient but task-irrelevant cues. Removing selective regulation also causes consistent degradation, indicating that multimodal observations and historical memory must be filtered according to the current task rather than being uniformly passed to the navigation policy.

\paragraph{Effect of Audio--Visual Congruency Gating.}

\begin{figure}[t]
\centering

\includegraphics[
    width=0.95\columnwidth
]{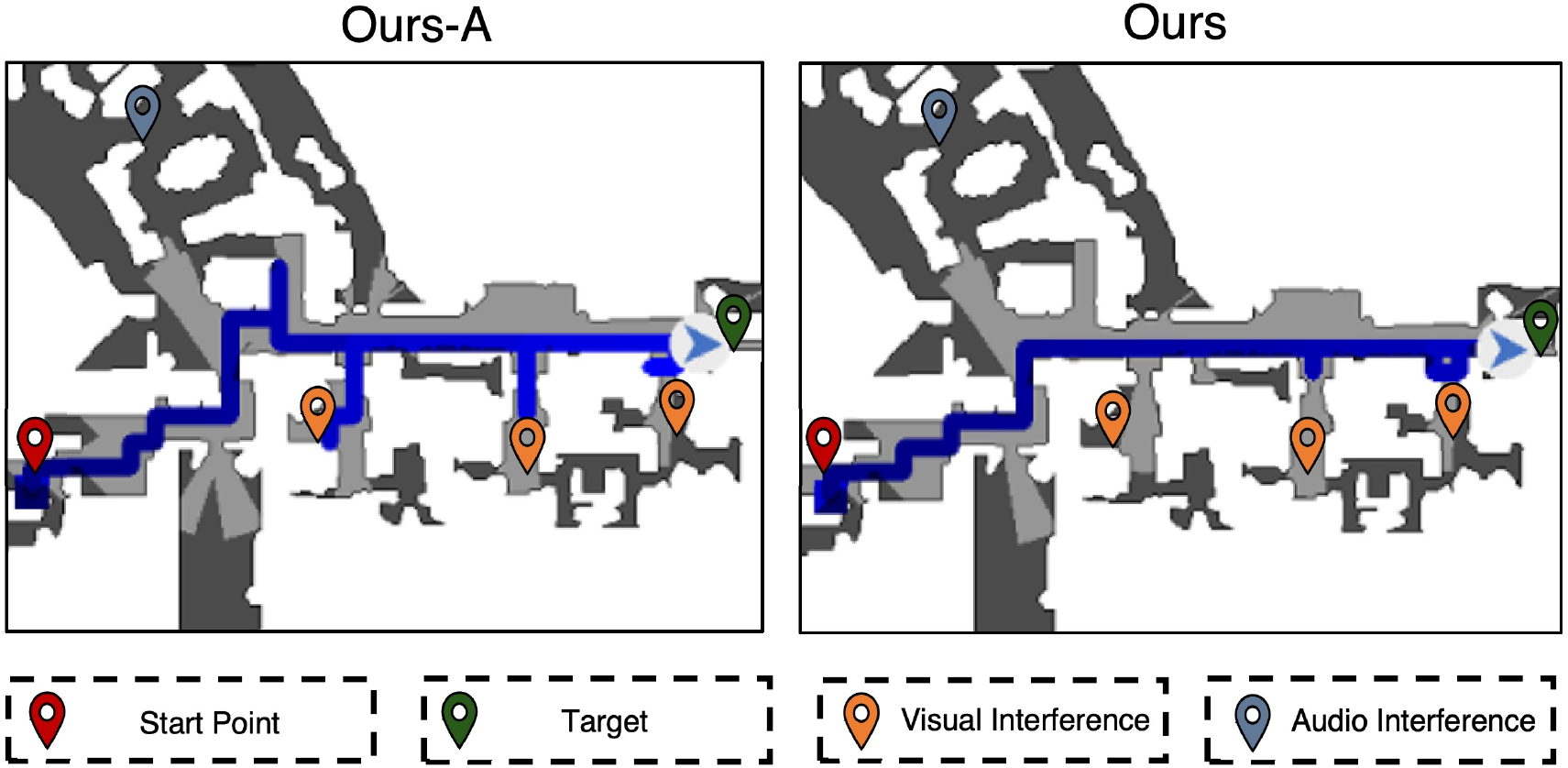}

\smallskip

\begin{tabular}{
    @{}c
    @{\hspace{0.01\columnwidth}}
    c@{}
}
    \includegraphics[
        width=0.485\columnwidth
    ]{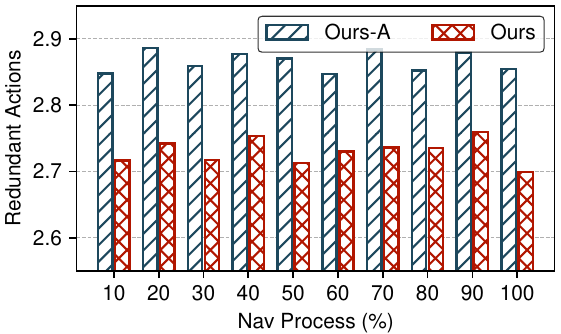}
    &
    \includegraphics[
        width=0.485\columnwidth
    ]{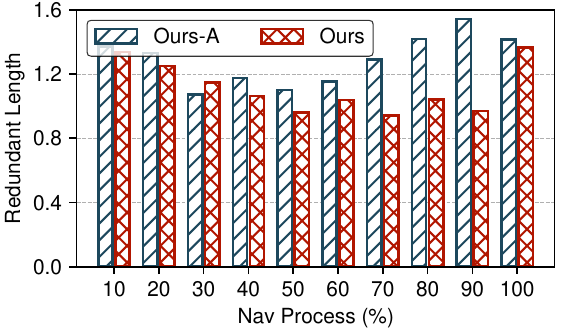}
\end{tabular}

\caption{Effect of audio--visual congruency gating.}
\label{fig:av-gating-analysis}

\end{figure}
Fig.~\ref{fig:av-gating-analysis} shows the degradation caused by removing audio--visual congruency gating. In the representative episode shown in the top panel, \textbf{Ours} follows a more direct trajectory, whereas \textbf{Ours-A} performs additional turns and local detours near target-related and interfering regions. Without congruency evaluation, candidate regions supported by only one modality are more likely to influence the navigation policy.

The redundant action and redundant path statistics in the bottom panels are averaged over all episodes in the test set. The bottom-left panel shows that \sysname executes fewer redundant actions throughout navigation. Jointly evaluating target semantics, audio--visual directional agreement, and top-down task modulation reduces unnecessary turning and repeated confirmation. The bottom-right panel shows that the ablated variant accumulates a longer redundant path, particularly during the middle and late stages, when the agent must distinguish the target from competing candidates. 
\begin{figure}[!b]
\centering

\includegraphics[
    width=0.95\columnwidth
]{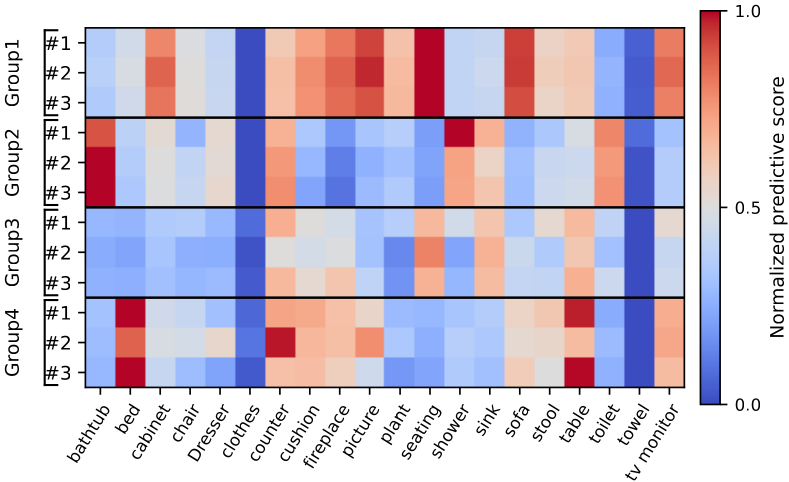}

\smallskip

\includegraphics[
    width=0.95\columnwidth
]{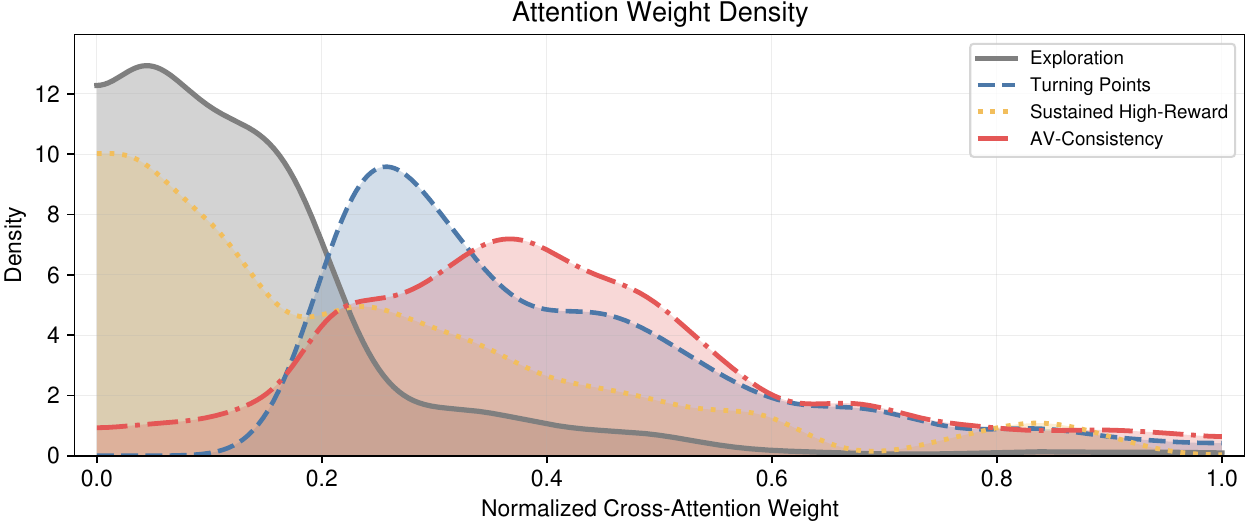}

\caption{Effect of PFC-inspired selective information regulation.}
\label{fig:pfc-regulation-analysis}

\end{figure}

\paragraph{Effect of Selective Information Regulation.}

Fig.~\ref{fig:pfc-regulation-analysis} analyzes selective regulation from perceptual and memory perspectives. The top panel shows test-set averages of furnishing-category prediction scores for four scene groups, with three instances per group. Instances within each group exhibit similar activation profiles, whereas different groups emphasize category subsets. These results suggest that the spatial task schema learns scene-conditioned category preferences rather than uniformly retaining observed categories. This pattern resembles schema-guided top-down regulation in biological systems, enhancing scene-relevant evidence while reducing distracting content.

The bottom panel reports average attention weights for different historical memory types over all test trajectories. Exploratory points concentrate in the low-weight region, suggesting that frequent but weakly informative observations contribute less to memory readout. Sustained high-reward points mainly receive low-to-moderate weights, consistent with temporal redundancy among target-directed states. Turning points shift toward intermediate weights, reflecting relevance to direction changes. Audio--visual consistency points show the clearest shift toward higher weights, indicating stronger emphasis on states containing target-confirmation evidence. This weighting pattern resembles the preference of biological PFC--hippocampal systems for memory states with different navigation characteristics~\cite{jadhav2012awake,shin2016multiple}. Table~\ref{tab:core-ablation} further supports contributions of the spatial task schema, perceptual filter, and memory retrieval and integration.

%% file: content/6-Con.tex
\section{Conclusion}

This study shows that audio--visual navigation requires not only
modality fusion, but also selective regulation of cross-modal evidence
and memory. BioAVNav addresses this challenge through
target-conditioned congruency evaluation and information regulation
before policy prediction. Its STS-inspired module enhances
target-consistent evidence and suppresses incongruent cues, while its
PFC-inspired module filters current observations and retrieves
decision-relevant memories. Results across multi-source and cross-room
settings demonstrate the effectiveness of both mechanisms, particularly
as distractors and search horizons increase. Overall, these findings
support biologically inspired regulation as a promising principle for
robust audio--visual navigation under partial observability.